\documentclass{icis}
\usepackage{authblk} 
\usepackage{graphicx}
\usepackage{xcolor}
\usepackage{amsmath}
\usepackage{tabularray} 
\title{Understanding and Improving LLM Reasoning Reliability in Multimodal Geometry Proofs}
\shorttitle{Reliable LLM Reasoning in Geometry Proofs}
\conference{Workshop on Information Technologies and Systems, 2026}

\usepackage[hidelinks]{hyperref}
\usepackage{tabularx}  % To have the table fill out the page
\usepackage{subfigure}
\usepackage{multirow}
\usepackage{amsmath}
 \usepackage{amssymb}
\usepackage{dsfont}

\begin{document}

\maketitle

% This is how you can force authors into the required template.
% Note the extra line between rows of authors to provide appropriate spacing
% The multicolumn at the bottom is only needed for odd numbers of authors

\bgroup
\begin{table}[!tbh]
\begin{tblr}{
colspec={Q[c,wd=0.45\textwidth] Q[c,wd=0.45\textwidth]},
width=\textwidth,
rowsep = 1pt,    % Adjust the space between rows
rows = {font=\fontsize{13pt}{15pt}\selectfont} % Apply font size and line height
}
\textbf{Junyi Liu}   &  \textbf{Stanley Kok}    \\
 Department of Information Systems and Analytics
 & Department of Information Systems and Analytics \\
National University of Singapore & National University of Singapore \\
 junyiliu@u.nus.edu & skok@comp.nus.edu.sg
    \end{tblr}
    \caption*{}
\end{table}
\vspace{-0.3in}
\egroup

% \begin{abstract}

% With the rapid growth of unstructured data from social media, reviews, and forums, text mining has become essential in Information Systems (IS) for extracting actionable insights. Summarization can condense fragmented, emotion-rich posts, but existing methods—optimized for structured news—struggle with noisy, informal content. Emotional cues are critical for IS tasks such as brand monitoring and market analysis, yet few studies integrate sentiment modeling into summarization of short user-generated texts. We propose a sentiment-aware framework extending extractive (TextRank) and abstractive (UniLM) approaches by embedding sentiment signals into ranking and generation processes. This dual design improves the capture of emotional nuances and thematic relevance, producing concise, sentiment-enriched summaries that enhance timely interventions and strategic decision-making in dynamic online environments.

%   \emph{\textbf{Keywords:} FinTech, Risk Prediction, Topology Data Analysis, Persistent Homology, Graph Neural Network}
  
% \end{abstract}

\section{Introduction}

% The rapid advancement of artificial intelligence (AI) has stimulated growing interest within the Information Systems (IS) community in the design and evaluation of AI-enabled computational artifacts \autocite{hevner2004design, sein2011action, abbasi2024pathways, dellermann2023design}. 
% Recent work highlights how large language models (LLMs) are increasingly embedded into digital platforms to support knowledge work, automate services, and enable new forms of human--AI collaboration \autocite{dellacqua2023navigating, schmidt2024generative, lier2025trustworthiness}. 

% Digital learning is a particularly important application domain for such systems. 
% LLM-based tools are increasingly used by students and instructors to generate explanations, solve problems, and support learning activities. 
% However, these systems can produce incorrect or unreliable reasoning, including hallucinated premises and invalid reasoning steps, which may mislead learners \autocite{sun2024investigating, liu2025bias, bauer2023expl, lu2025can}. 
% This issue is especially important in educational settings, where users may rely on generated solutions without fully verifying their correctness. 
% As generative AI becomes more integrated into learning environments, improving the reliability of these computational artifacts becomes an increasingly important design challenge.

The rapid advancement of generative artificial intelligence (AI), particularly large language models (LLMs), has attracted increasing attention from the Information Systems (IS) community due to their growing integration into knowledge-intensive applications.
LLMs have demonstrated remarkable capabilities in generating content, solving complex problems, and supporting human decision-making, and are increasingly adopted across diverse IS applications, including intelligent information retrieval, document automation, decision support, and human--AI collaboration \autocite{  schmidt2024generative}.
Recent IS research has examined the impact of generative AI on users, organizations, and digital work, highlighting both the opportunities and challenges associated with its widespread adoption \autocite{ lier2025trustworthiness}.

Despite these advances, the reliability of LLM-generated reasoning remains a fundamental challenge.
Current LLMs may still produce hallucinated information, unsupported reasoning, and logically inconsistent conclusions, particularly in tasks requiring complex and structured reasoning \autocite{bauer2023expl,lu2025can}.
Such reliability issues are especially critical in AI-assisted educational applications, where students increasingly rely on LLMs to generate explanations and solve mathematical problems. In these settings, incorrect reasoning may directly affect learners' understanding, making verifiable reasoning as important as the final answer.

% Despite these advances, the reliability of LLM-generated reasoning remains a fundamental challenge.
% Current LLMs may still produce hallucinated information, unsupported reasoning, and logically inconsistent conclusions, particularly in tasks requiring complex and structured reasoning 
% %\autocite{sun2024investigating, liu2025bias,bauer2023expl, lu2025can}
% \autocite{liu2025bias,bauer2023expl, lu2025can}
% .
% Such reliability issues become especially critical in IS applications where LLMs are expected to generate explanations, recommendations, or other reasoning-intensive outputs that support users' understanding and decision-making.
% Unlike conventional information retrieval or text generation tasks, many real-world applications require reasoning processes that are not only plausible but also logically verifiable.
% This requirement is particularly important in AI-assisted educational settings, where students increasingly rely on LLMs to generate explanations and solve mathematical problems. In such scenarios, reasoning quality is often as important as the final answer, since incorrect explanations may directly affect students' understanding and learning.

These challenges become particularly salient in geometry proof problems. 
Such problems are both important and difficult in school-level mathematics, where proof construction is central to mathematical reasoning, and is often challenging for learners. 
At the same time, geometry proof poses substantial challenges for LLMs. 
Unlike many academic tasks that rely primarily on textual input, geometry problems require reasoning jointly over diagrams and textual descriptions, making them inherently multimodal. 
Moreover, correctness in proof tasks largely depends not only on the final conclusion but also on the validity of intermediate reasoning steps. 
As a result, reasoning errors may be difficult to detect and can propagate through the proof process.

\begin{figure}[h]
\[
\begin{array}{|c|}
\hline \\[-11pt]
\includegraphics[scale = 0.45]{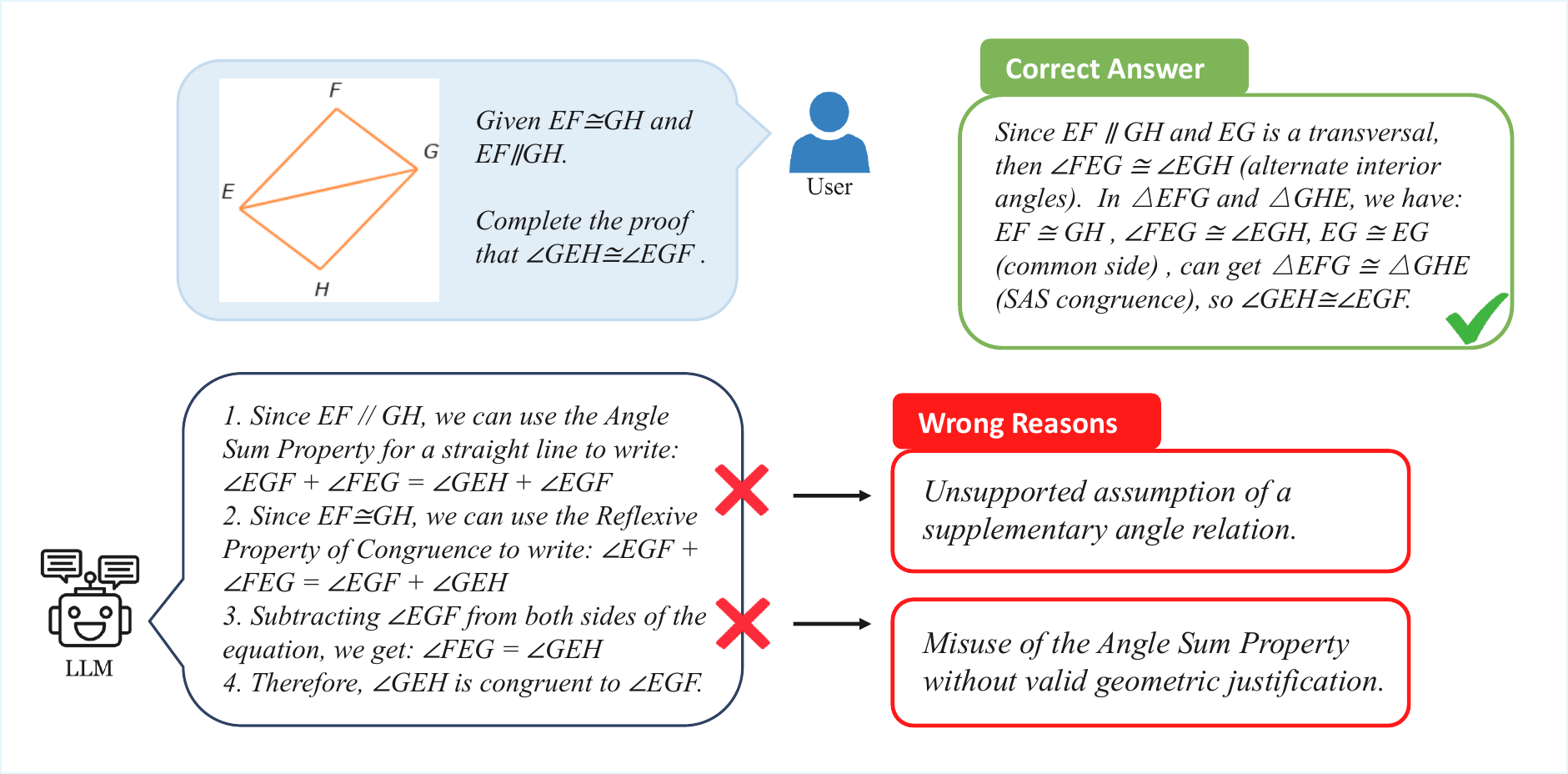} \\[-4pt]
\hline
\addstackgap[7pt]{{\usefont{T1}{ptm}{b}{n}Figure 1.\hspace{0.09cm} Example of incorrect LLM-generated geometry proof.}}\\
\hline
\end{array}
\]
\label{fig:intro1}
\end{figure}

For example, consider the geometry problem shown in Figure~1, where $EF \cong GH$ and $EF \parallel GH$, and the goal is to prove $\angle GEH \cong \angle EGF$. 
The LLM-generated proof contains a substantive reasoning error: it assumes an unjustified angle relationship and derives the conclusion from an unsupported premise. 
Such errors reflect problematic reasoning strategies rather than minor omissions, making them difficult for learners to detect.

% Preliminary analysis further suggests that LLM-generated solutions can exhibit recurring reasoning errors, including unsupported inference, hallucinated facts, and incorrect theorem application. 
% These observations indicate that improving the reliability of reasoning is important for deploying LLMs in educational settings and motivate the need for computational artifacts that support reasoning verification rather than answer generation alone.

% This limitation motivates our central research question: how can we reduce reasoning failures and improve the reliability of LLM-generated problem solving in digital learning?

The example above illustrates that LLM-generated solutions can exhibit reasoning errors, including unsupported inference, hallucinated facts, and incorrect theorem application.
However, a broader understanding of such failures requires examining whether these errors follow recurring patterns across different geometry reasoning tasks.
This motivates our first research question: What patterns characterize reasoning failures in LLM-generated geometry proofs?

To investigate this question, we perform a process-level error analysis of LLM-generated geometry proofs in our experimental evaluation, where reasoning failures are categorized and their distributions across different problem types are summarized in Table 1. Understanding these failure patterns provides insights into the reliability challenges of current LLM-based geometry reasoning and motivates the development of mechanisms for improving reasoning reliability. This leads to our second research question: How can we reduce reasoning failures and improve the reliability of LLM-generated geometry reasoning? 

To address this challenge, we develop a verification framework that integrates multimodal grounding with symbolic reasoning to support reliable LLM-based geometry problem solving. The framework first transforms diagram-text inputs into a grounded symbolic representation, enabling explicit construction and deductive verification of geometric reasoning trajectories. These verified symbolic trajectories are then provided as structured feedback to guide the revision of LLM-generated proofs, forming a verification-correction process that improves reasoning reliability.

% The proposed framework supports reliable LLM reasoning in digital learning through verification-guided proof generation. Preliminary results provide evidence of its potential, while broader evaluation and refinement remain ongoing.

% This paper makes the following contributions:
% \begin{itemize}
%     \item We design a verification framework as a computational artifact to improve the reliability of LLM reasoning in digital learning contexts.

%     \item We introduce a verification--correction mechanism that identifies and revises erroneous intermediate reasoning steps in LLM-generated geometry proofs.

%     \item We empirically evaluate the proposed framework on geometry proof tasks and demonstrate its effectiveness in reducing reasoning errors and improving the consistency and trustworthiness of generated solutions.
% \end{itemize}
\section{Related Work}

\subsection{Generative AI in Information Systems}

Generative artificial intelligence (GenAI) has rapidly emerged as an important research area in Information Systems (IS), transforming how intelligent systems generate content, support decision making, and facilitate human--AI interaction.
Among various GenAI technologies, large language models (LLMs) have become the dominant foundation for a wide range of IS applications.
Recent studies have demonstrated their adoption in knowledge seeking, creativity support, recommender systems, organizational workflows, human behavior simulation, and decision support \autocite{lin2025can, wang2025user, zhou2024can}.
These studies collectively suggest that GenAI is evolving from an exploratory technology to an increasingly integrated component of IS.

As GenAI becomes more widely deployed, IS research has also begun to investigate its limitations, including hallucinations, biased outputs, and unreliable reasoning \autocite{susarla2023janus}.
While these studies have substantially advanced the understanding of GenAI capabilities and risks, comparatively less attention has been devoted to verification mechanisms that explicitly validate LLM-generated reasoning before it is presented to users.

\subsection{Reliability of AI-Generated Reasoning in Information Systems}

The reliability of AI-generated outputs has become an increasing concern in IS, particularly as LLMs are integrated into decision support and knowledge-intensive applications \autocite{chau2025research}. 
Prior research suggests that users may struggle to detect inaccuracies in AI-generated information even when explainability mechanisms are available \autocite{bauer2023expl}. 
Related work further shows that imperfect algorithmic outputs may influence beliefs and decisions in unintended ways \autocite{bauer2024mirror, grand2026best}.

These concerns are further compounded by biases, trust calibration challenges, and limitations in human oversight of AI-assisted decisions \autocite{hu2026human,   lu2025can, fugener2022cognitive}. 
Taken together, this literature highlights growing concerns over the reliability of AI outputs and users’ ability to detect errors. 
However, much of this work focuses on output quality, trust, or user behavior, with less attention to the reliability of the reasoning processes that generate those outputs.
Our work builds on this gap by exploring a verification-oriented computational artifact aimed at improving reasoning reliability in multimodal digital learning tasks.

\subsection{Multimodal Mathematical Reasoning}

Recent advances in generative AI have stimulated growing interest in multimodal mathematical reasoning within Information Systems (IS), particularly in educational settings where intelligent systems are increasingly expected to interpret visual and textual information while generating reliable mathematical explanations. Unlike conventional question answering, these applications require models not only to produce correct answers but also to provide reasoning processes that users can understand and trust.

Recent research has substantially advanced multimodal mathematical reasoning through new benchmarks and geometry reasoning systems. Representative datasets such as  UniGeo support multimodal reasoning over diagrams and natural language \autocite{chen2022unigeo}. More recently, systems such as G-LLaVA and AlphaGeometry have demonstrated strong capabilities in geometry theorem proving by combining multimodal understanding with formal reasoning \autocite{gao2025gllava, trinh2024solving}.

Despite these advances, existing research has primarily focused on improving theorem-proving performance and benchmark accuracy. Comparatively less attention has been devoted to verifying the correctness of generated reasoning before it is presented to users, particularly in educational scenarios where reasoning quality is as important as the final answer. This limitation motivates verification-oriented approaches that improve the reliability and trustworthiness of multimodal mathematical reasoning.
\section{Background}

\subsection{Multimodal Reasoning with Vision-Language Models}

Vision-language models (VLMs) extend language models to jointly process visual and textual inputs, enabling reasoning over multimodal data. 
Such models have shown strong performance in tasks that require interpreting diagrams and generating grounded explanations. 
However, multimodal reasoning remains challenging due to imperfect alignment between visual and textual representations, which can introduce errors that propagate through subsequent reasoning steps and affect output reliability.

\subsection{Geometry Proof as a Multimodal Reasoning Problems}

Geometry proof problems require deriving logically valid conclusions from given conditions through step-by-step deduction. 
Unlike numerical or multiple-choice tasks, correctness depends on the validity of the entire reasoning process rather than the final answer alone. 
These problems are inherently multimodal, as textual descriptions are often incomplete and must be interpreted together with diagrams to recover implicit geometric relations. 
This combination of multimodal grounding and sequential reasoning makes geometry proofs particularly challenging for AI systems.

% \subsection{Problem Formulation}

% We study multimodal geometric theorem proving under incomplete specifications. The input consists of a textual description $T$ and a corresponding diagram $F$, where the text provides partial geometric constraints and the diagram encodes additional structural information.

% The objective is to recover an executable symbolic construction $\mathcal{C}^*$ together with a formal proof $M$. The construction $\mathcal{C}^*$ must satisfy four properties: (i) executability, enabling deterministic reconstruction; (ii) geometric consistency with $(T,F)$; (iii) formal verifiability for symbolic deduction; and (iv) grounding in observed geometric relations.
% \input{problem.tex}
\section{Our Proposed Models}
We explore a modular verification framework designed to help large language models (LLMs) detect and correct errors in geometry proof generation. 
The goal is to mitigate incorrect reasoning steps that may mislead users.
As shown in Figure~2, the framework first generates a candidate proof and performs validation. 
If validation fails, a structured pipeline is invoked consisting of three modules: (i) multimodal grounding, (ii) symbolic construction, and (iii) deductive reasoning, followed by feedback-guided proof revision through the LLM. 
This process iterates until the target goal is entailed, after which the verified symbolic reasoning is fed back to the LLM as structured feedback to revise and regenerate a corrected and more reliable proof explanation.

% As an initial computational artifact, the framework is intended to support verification-guided reasoning generation rather than provide a fully optimized end-to-end solution.

\begin{figure}[h]
\[
\begin{array}{|c|}
\hline \\ [-11pt]
\includegraphics[scale = 0.5]{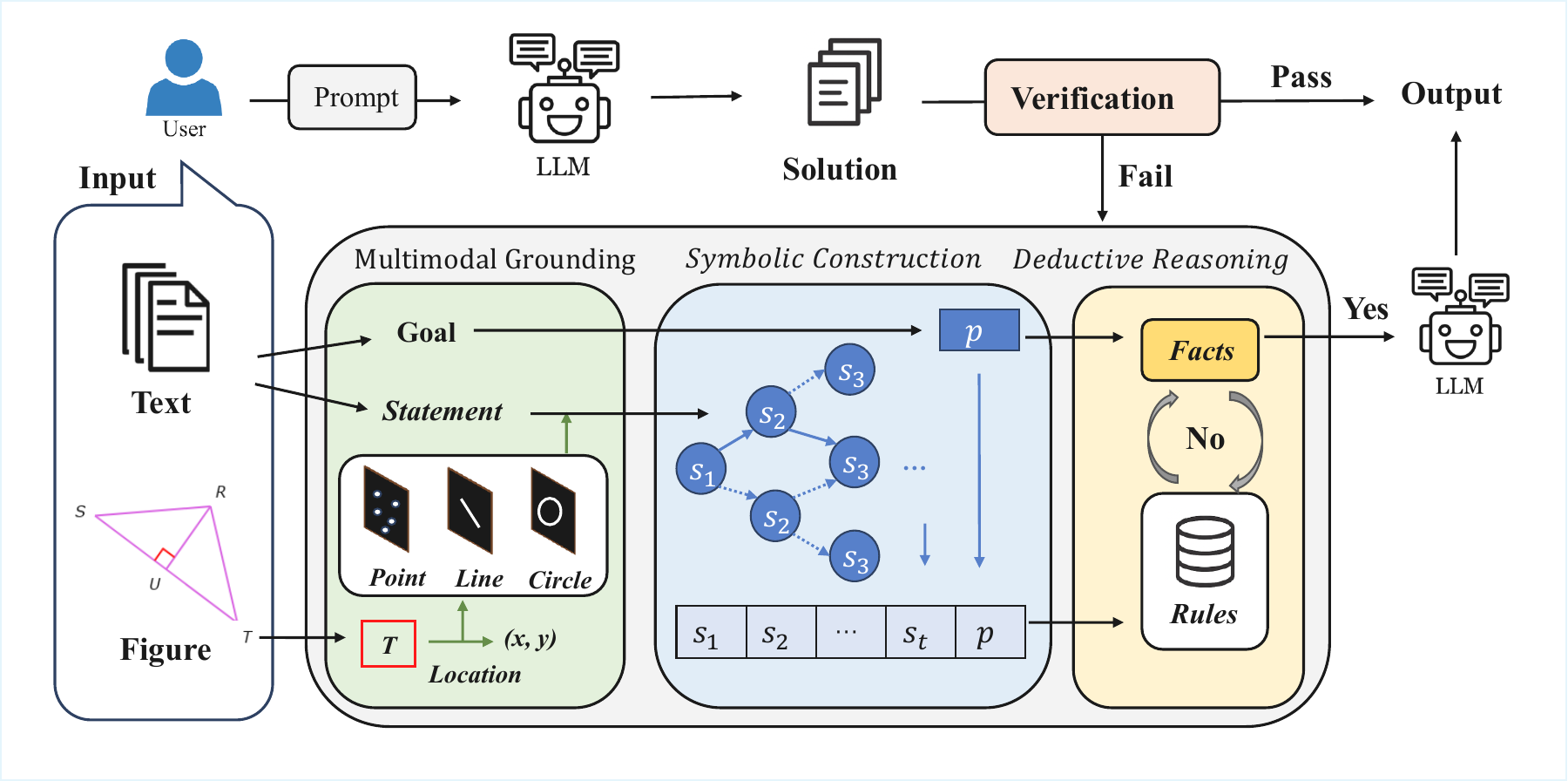} \\ [-4pt]
\hline
\addstackgap[7pt]{{\usefont{T1}{ptm}{b}{n}Figure 2.\hspace{0.09cm} Our Verification Framework for Geometry Proofs.}}\\
\hline
\end{array}
\]
% \caption*{}\label{{fig:framework}}
\end{figure}
% \vspace{-0.9cm}

\subsection{Multimodal Grounding}

Information systems increasingly operate on multimodal data that combine visual and textual information \autocite{daft1986equivocality, cao2025relevancy}. 
In geometry problem solving, this creates a grounding challenge, as essential information is distributed across diagrams and textual descriptions. 
To support reliable reasoning, we transform multimodal inputs into a structured symbolic state.

We represent the grounded state as
\[
\mathcal{S} = (\mathcal{P}, \mathcal{E}, \mathcal{G}),
\]
where $\mathcal{P}$ denotes geometric entities, $\mathcal{E}$ denotes structural primitives such as lines and circles, and $\mathcal{G}$ denotes geometric relations.

% The construction of $\mathcal{S}$ consists of three steps. 
% First, visual grounding extracts point labels and spatial locations from the diagram using OCR-based preprocessing. 
% Second, diagram parsing identifies geometric primitives and structural relations, enabling recovery of objects such as lines, circles, and their connections. 
% Third, symbolic alignment links textual labels with visual entities through spatial correspondence and consistency constraints.

The construction of $\mathcal{S}$ consists of three stages: visual anchoring, geometric parsing, and symbolic alignment.
First, visual anchoring extracts labeled symbols from the diagram while preserving their spatial locations. 
Specifically, an OCR-based mapping
\(
\Psi: I \in \mathbb{R}^{H\times W\times3}
\rightarrow
\{(\ell_k,c_k)\}_{k=1}^{M}
\)
identifies a set of labeled symbols, where $\ell_k$ denotes the recognized label and $c_k$ denotes the corresponding spatial location. 
This step provides spatially anchored observations from the visual input rather than directly inferring geometric relations.

Second, geometric parsing reconstructs the visible geometric structure from these anchored observations. 
Given $\{(\ell_k,c_k)\}_{k=1}^{M}$, the parsing process is formulated as
\[
\Gamma:\{(\ell_k,c_k)\}_{k=1}^{M}
\rightarrow
(\mathcal P,\mathcal E),
\]
where $\mathcal P$ denotes geometric entities and $\mathcal E$ denotes structural primitives such as lines, circles, and incidence relations. 
Importantly, the parsing process only recovers structures supported by the observed diagram and does not introduce additional geometric assumptions.

Third, symbolic alignment integrates the OCR-detected labels with the geometric entities and relations recovered by PGDP. 
Because labels detected from the image and geometric entities recovered from parsing are obtained from different representations, we establish an injective mapping
\(
\phi:\mathcal L\rightarrow\mathcal P.
\)
The correspondence is determined by minimizing an alignment cost
\(
C_{ki}=\|c_k-p_i\|_2^2+\lambda c_{ki}^{\mathrm{aux}},
\)
where $c_k$ denotes the OCR location, $p_i$ denotes the coordinate of a parsed geometric entity, and $c_{ki}^{\mathrm{aux}}$ captures additional structural consistency.

The resulting representation explicitly encodes primitives (e.g., \texttt{Line(S,T)}, \texttt{Circle(A,B,C)}) and relations (e.g., incidence) in a unified symbolic form that is both drawable and verifiable. 
This grounded state provides the structured basis for subsequent construction tree generation and deductive reasoning.

\subsection{Symbolic Construction}

Following multimodal grounding, the system transforms the symbolic state into an executable representation for reasoning and verification. 
In line with prior IS work on structured representations \autocite{wand2002conceptual, gemino2020complexity}, this representation organizes geometric entities and their dependencies in an explicit and operational form.

% Formally, the construction program is defined as an ordered sequence of steps,
% \[
% \mathcal{C} = \{L_t\}_{t=1}^{T},
% \]
% where each step $L_t$ introduces new entities based on previously constructed ones.

% We further organize $\mathcal{C}$ as a symbolic construction tree, where nodes correspond to construction steps and edges encode dependency relations. 
% Each entity is defined through explicit operations (e.g., intersection, projection, or angle bisector) applied to existing entities.

%To ensure executability, each construction step depends only on existing entities, and each entity is introduced exactly once.
% The resulting construction program provides a causal and verifiable geometric specification, serving as the structured basis for subsequent deductive reasoning.

Given the grounded symbolic specification 
\(
\mathcal{S}=(\mathcal{P},\mathcal{E},\mathcal{G}),
\)
we synthesize an executable construction program that specifies how the geometric configuration can be generated from basic constructive operations. 
While $\mathcal{S}$ describes the entities and relations contained in the final configuration, it does not explicitly define the causal order in which these entities should be introduced. 
Therefore, construction synthesis aims to recover an ordered sequence of constructive operations:
\(
\mathcal{S}\rightarrow\mathcal{C},
\)
where $\mathcal{C}=\{L_t\}_{t=1}^{T}$ denotes the resulting construction program.

Each construction step $L_t$ introduces one or more new entities through explicit geometric operators (e.g., intersection, projection, or angle bisector) applied to previously constructed entities. 
Formally, a construction step is represented as
\[
L_t:
S_t=
\bigwedge_{k=1}^{m_t}
\Phi_t^{(k)}
(S_t,\mathbf{u}_t^{(k)}),
\]
where $S_t\subseteq\mathcal{P}$ denotes the entities introduced at step $t$, and $\mathbf{u}_t^{(k)}\subseteq\mathcal{P}$ denotes the previously constructed entities involved in the $k$-th operation. 
The conjunction of multiple operators allows a newly introduced entity to be uniquely determined by multiple geometric constraints.

The dependencies among construction steps define the causal order of geometric generation. 
To ensure constructive validity, each operation can only depend on entities introduced by previous steps, and each entity is introduced exactly once:
\[
\mathbf{u}_t^{(k)}\subseteq\bigcup_{t'<t}S_{t'}\quad(\forall k),
\qquad
S_t\cap\bigcup_{t'<t}S_{t'}=\varnothing.
\]
The first constraint guarantees that every construction operation only uses available entities, while the second prevents duplicate definitions of the same entity. 
Together, these constraints ensure that $\mathcal C$ defines an executable construction sequence with well-defined causal dependencies.
The synthesis process terminates when all entities in the grounded specification have been introduced:
\(
\bigcup_{t=1}^{T}S_t=\mathcal P,
\)
yielding a complete constructive specification for subsequent deductive reasoning.

\subsection{Deductive Reasoning and Verification}

Given the executable construction program, the final stage performs symbolic deductive reasoning over the geometric configuration. 
In line with prior IS work on structured reasoning representations \autocite{lee1994formalisms}, this stage uses an explicit fact-based formulation to support verifiable inference.

We model reasoning as an iterative expansion of a fact base using a predefined rule base. 
Formally, the system maintains
\[
\mathcal{F}_{t+1} = \mathcal{F}_t \cup \Delta_t,
\]
where $\mathcal{F}_t$ denotes the current fact set and $\Delta_t$ represents newly inferred facts obtained through rule application. 
The rule base includes geometric axioms and domain-specific inference rules grounded in the construction program.

Each derived fact is linked to its supporting rules and antecedents, forming an explicit dependency structure that enables traceable verification. 
The reasoning process continues until the target proposition is derived or no further facts can be inferred. 
The resulting dependency structure provides a symbolic reasoning trajectory $\tau$ that records the verified inference process supporting the target proposition. 

%This trajectory is returned to the LLM as structured feedback, allowing the model to identify unsupported reasoning and revise its original explanation. 
Unlike simple retry-based correction, which relies on the LLM to regenerate its reasoning, our framework provides symbolic reasoning trajectories as structured feedback to guide proof revision.
Formally, the verification--correction process can be represented as
\(
(y,\tau)\mapsto \hat{y},
\)
where $y$ denotes the original LLM-generated proof explanation, $\tau$ denotes the symbolic reasoning trajectory obtained through deductive reasoning, and $\hat{y}$ denotes the revised explanation guided by verification.
\section{Experiments}

\subsection{Dataset}

% \subsection{Setup}

We conduct experiments on the geometric theorem proving subset of the UniGeo dataset~\autocite{chen2022unigeo}, which contains large-scale high-school geometry problems collected from the IXL platform. 
We extract all proving tasks, resulting in 9,305 samples, and split them into training, validation, and test sets with a 14:3:3 ratio. 
Each problem is annotated with one of five geometric relation types: parallelism, triangles, quadrilaterals, congruence, and similarity.

% To reflect realistic problem-solving scenarios, we modify the input format such that each instance consists of a diagram and an incomplete textual description, mirroring how students encounter geometry proof tasks.

\subsection{Evaluation}

% Following the process-level evaluation perspective of ProcessBench~\autocite{processbench}, we analyze reasoning quality based on intermediate steps rather than final answers alone. 
% We categorize reasoning errors into six types: (i) unjustified step, (ii) hallucinated fact, (iii) theorem misuse, (iv) logical error, (v) notation error, and (vi) incomplete proof. 

% This taxonomy captures structural deficiencies in model-generated reasoning, enabling fine-grained analysis of error patterns beyond output correctness.

% To characterize the reliability issues of LLM-generated geometry proofs, we first conduct a process-level error analysis following the evaluation perspective of ProcessBench~\autocite{processbench}. 
% Rather than evaluating only final answers, we examine proof-generation processes and categorize erroneous reasoning behaviors into six types: (i) unjustified step, (ii) hallucinated fact, (iii) theorem misuse, (iv) logical error, (v) notation error, and (vi) incomplete proof. 
% The resulting error distributions are used to analyze the prevalence and characteristics of different reasoning failures.

% To evaluate the effectiveness of the proposed verification framework, we further measure proof verification accuracy, defined as the proportion of generated proofs that are successfully verified as logically valid. 
% This metric evaluates whether verification-guided reasoning improves the reliability and correctness of LLM-generated geometry proofs.

We conduct two types of evaluation to characterize and improve the reliability of LLM-generated geometry proofs. 
First, following the process-level evaluation perspective of ProcessBench~\autocite{processbench}, we analyze reasoning failures beyond final answer correctness. 
Each generated proof is examined at the reasoning-step level and categorized into six error types: (i) unjustified step, (ii) hallucinated fact, (iii) theorem misuse, (iv) logical error, (v) notation error, and (vi) incomplete proof. 
This analysis reveals the prevalence and characteristics of different failure modes in LLM-generated proofs.

Second, we evaluate the overall reasoning performance using proof accuracy, which measures the proportion of generated proofs that are correctly solved. 
The accuracy is defined as:
\(
\mathrm{Accuracy}=
\frac{N_{\mathrm{correct}}}{N_{\mathrm{total}}},
\)
where $N_{\mathrm{correct}}$ denotes the number of correctly generated proofs and $N_{\mathrm{total}}$ denotes the total number of evaluated problems.

\subsection{Models}

We evaluate our framework on \textbf{LLaVA-1.6-Mistral-7B}~\autocite{liu2024llava16}  built on the Mistral-7B-Instruct backbone~\autocite{jiang2023mistral} 
and  \textbf{Qwen3-VL-8B}~\autocite{bai2025qwen3}.
% representing mid- and large-scale models optimized for instruction-following tasks. 
These models exemplify the growing adoption of flexible LLMs within IS contexts.
Experimental settings are standardized across models for comparability, using a decoding temperature of 0.7, token-level streaming, and a maximum token limit of 1024.
% Experimental settings are standardized across models for comparability. we adopt a decoding temperature of 0.7 and enable token-level streaming, with a maximum token limit of 1024 .

%\subsection{Error Analysis}

% To examine reasoning reliability, we analyze the percentage distribution of error types in LLM-generated geometry proofs. 
% Following a process-level taxonomy, we categorize errors into unjustified steps, hallucinated facts, theorem misuse, logical errors, notation errors, and incomplete proofs.

% As shown in Table~1, structural reasoning errors (e.g., hallucinated facts and theorem misuse) account for a substantial proportion of errors across tasks, while notation errors and incomplete proofs are also prevalent in more complex settings. 
% These observations suggest that reasoning failures are systematic rather than isolated, providing motivation for verification mechanisms that ensure the correctness of generated proofs.

\subsection{Results}

\subsubsection{Error Analysis}

\bgroup
\def\arraystretch{1.3}
\footnotesize
\begin{table}[ht]
\centering
\begin{tabular}{|
>{\centering\arraybackslash}p{1.2cm}|
>{\centering\arraybackslash}p{2.95cm}|
>{\centering\arraybackslash}p{1.85cm}|
>{\centering\arraybackslash}p{1.4cm}|
>{\centering\arraybackslash}p{2.35cm}|
>{\centering\arraybackslash}p{2.05cm}|
>{\centering\arraybackslash}p{1.7cm}|}
\hline
\multirow{2}{*}{\textbf{Model}} & \multirow{2}{*}{\textbf{Error Type}}
& \multicolumn{5}{c|}{\textbf{Problem Category}} \\ \cline{3-7}
& & \textbf{Parallelism} & \textbf{Triangle} & \textbf{Quadrilateral} & \textbf{Congruence} & \textbf{Similarity} \\ \hline
\multirow{7}{*}{LLaVA} 
& Unjustified step & 3.51 & 3.27 & 2.87 & 4.72 & 0.40 \\
& Hallucinated fact & 31.59 & 22.20 & 13.98 & 28.74 & 18.52 \\
& Theorem misuse & 22.23 & 10.19 & 7.28 & 13.08 & 5.63 \\
& Logical error & 14.04 & 1.09 & 0.57 & 1.50 & 1.61 \\
& Notation error & 9.36 & 22.92 & 22.21 & 39.87 & 41.87 \\
& Incomplete proof & 1.17 & 0.00 & 1.92 & 1.29 & 25.76 \\
& Correct & 18.10 & 40.28 & 51.20 & 10.77 & 6.18 \\
\hline
\multirow{7}{*}{Qwen} 
& Unjustified step & 4.69 & 1.53 & 3.08 & 2.65 & 5.77 \\
& Hallucinated fact & 6.25 & 3.57 & 2.37 & 5.03 & 3.77 \\
& Theorem misuse & 25.79 & 31.63 & 17.77 & 31.79 & 10.20 \\
& Logical error & 0.00 & 0.00 & 0.47 & 0.00 & 1.77 \\
& Notation error & 10.16 & 23.44 & 20.11 & 34.46 & 16.41 \\
& Incomplete proof & 3.91 & 10.20 & 11.12 & 12.99 & 9.53 \\
& Correct & 36.10 & 29.17 & 44.58 & 13.08 & 39.67 \\
\hline

\hline
\multicolumn{7}{|c|}{
    \addstackgap[3.5pt]{\normalsize{\usefont{T1}{ptm}{b}{n}Table 1.\hspace{0.09cm} Distribution of reasoning error types (\%) across geometric problem categories.}}
} \\ 
% \multicolumn{7}{|c|}{
%     \addstackgap[3.5pt]{\normalsize{\usefont{T1}{ptm}{b}{n}for Qwen and LLaVA.}}
% } \\ [4pt] 
\hline

\end{tabular}
\label{tab:error_distribution}
\end{table}
\egroup

To characterize failures in LLM-generated geometry proofs, we conduct a process-level error analysis following the perspective of ProcessBench~\autocite{processbench}. 
Rather than evaluating only final correctness, we examine erroneous reasoning behaviors throughout the proof generation process. 
Each erroneous reasoning step is categorized into six types: (i) unjustified step, (ii) hallucinated fact, (iii) theorem misuse, (iv) logical error, (v) notation error, and (vi) incomplete proof.

As shown in Table~1, hallucinated facts and theorem misuse represent dominant failure modes across multiple problem categories, indicating that LLMs frequently struggle with grounding geometric facts and applying appropriate reasoning rules. 
Notation errors and incomplete proofs also become more prevalent in complex problem categories, suggesting that longer reasoning processes introduce additional reliability challenges. 
These findings demonstrate that reasoning failures are systematic rather than isolated, motivating verification mechanisms that can identify unsupported reasoning and guide the correction of LLM-generated proofs.

% \subsection{Results}

% Table~2 provides preliminary evidence that the framework improves proof accuracy across both models, with larger gains on tasks requiring multi-step reasoning such as quadrilateral and congruence problems. 
% These results suggest the promise of verification-based reasoning support for LLM-generated proofs.

% Table~2 reports the accuracy (\%) of base models and our framework.
% Overall, our method improves performance across both models, with accuracy increasing from 19.31\% to 44.85\% for LLaVA and from 38.35\% to 47.19\% for Qwen. The improvements are particularly substantial in tasks where baseline performance is low (e.g., quadrilateral and congruence problems), while gains are more limited when the base models already achieve relatively strong performance. 
% This pattern suggests that verification-guided reasoning is especially effective in error-prone settings, where it can correct flawed reasoning and provide larger improvements.
% These results provide preliminary evidence that verification-guided reasoning can improve the reliability of LLM-generated proofs.

\subsubsection{Performance Comparison}

\bgroup
\def\arraystretch{1.3}
\footnotesize
\begin{table}[ht]
    \centering
    \begin{tabular}{|l|
        >{\centering\arraybackslash}p{2.6cm}|
        >{\centering\arraybackslash}p{2.6cm}|
        >{\centering\arraybackslash}p{2.6cm}|
        >{\centering\arraybackslash}p{2.6cm}|}
        \hline
        \multirow{3}{*}{\textbf{Task}} 
        & \multicolumn{4}{c|}{\textbf{Methods (\%)}} \\ \cline{2-5}

        & \multicolumn{2}{c|}{\textbf{LLaVA-1.6-Mistral-7B}} 
        & \multicolumn{2}{c|}{\textbf{Qwen3-VL-8B}} \\ \cline{2-5}

        & \textbf{Base} & \textbf{Ours} & \textbf{Base} & \textbf{Ours} \\ \hline

\textbf{Parallel} & 40.28 & 40.28 & 29.17 & 31.94 \\
\textbf{Triangle} & 59.64 & 59.64 & 59.04 & 59.04 \\
\textbf{Quadrilateral} & 10.77 & 40.38 & 13.08 & 41.92 \\
\textbf{Congruent} & 6.18 & 41.09 & 44.89 & 44.89 \\
\textbf{Similarity} & 17.37 & 47.46 & 51.27 & 53.39 \\
\textbf{Total} & 19.31 & 44.85 & 38.35 & 47.19 \\
        \hline

        \multicolumn{5}{|c|}{
            \addstackgap[3.5pt]{\normalsize{\usefont{T1}{ptm}{b}{n}Table 2.\hspace{0.09cm} Accuracy (\%) comparison on geometric proving problems.}}
        } \\
        % \multicolumn{5}{|c|}{
        %     \addstackgap[3.5pt]{\normalsize{\usefont{T1}{ptm}{b}{n}across five sub-tasks and overall performance.}}
        % } \\ [4pt] 
        \hline
    \end{tabular}
    \label{tab:proving}
\end{table}
\egroup

Table~2 reports the proof accuracy (\%) comparison between the base models and our framework across five geometric proving tasks. 
Overall, the proposed framework improves accuracy for both models, increasing from 19.31\% to 44.85\% for LLaVA and from 38.35\% to 47.19\% for Qwen. 
The improvements are particularly pronounced on quadrilateral and congruence problems, where the baseline models achieve relatively lower accuracy, while gains are smaller on tasks where the base models already perform well. 
These results indicate that the framework provides more substantial improvements on challenging problem categories that require more complex reasoning processes.

% \subsection{Statistical Significance}

% \subsection{Ablation Study}

% \subsection{Efficiency Analysis}

% \subsection{Illustrative Example}

% \input{manager.tex}
\section{Conclusion and Future Work}

In this work, we investigate the reliability of LLM-based geometry reasoning by conducting a process-level analysis of LLM-generated proofs and characterizing recurring reasoning failure patterns. 
To address these challenges, we develop a verification framework integrating multimodal grounding, symbolic construction, and deductive reasoning to provide structured feedback for proof correction. Experiments demonstrate that our framework improves the accuracy of LLM-generated geometry proofs. Future work will explore broader evaluations across datasets and models and extensions to other mathematical and multimodal reasoning tasks.

\printbibliography

\end{document}